\documentclass[11pt]{article}

\usepackage[preprint]{acl}
\usepackage{times}
\usepackage{latexsym}
\usepackage[T1]{fontenc}
\usepackage[utf8]{inputenc}
\usepackage{microtype}
\usepackage{inconsolata}
\usepackage{graphicx}
\usepackage{amsmath,booktabs,tabularx,array,enumitem}
\usepackage{tikz}
\usetikzlibrary{arrows.meta,positioning,calc}

\setlist{nosep,leftmargin=*}

\definecolor{cGen}{HTML}{8C96A3}
\definecolor{cCtl}{HTML}{E39B3A}
\definecolor{cVal}{HTML}{F2C94C}
\definecolor{cSum}{HTML}{C9CED6}
\definecolor{cPlan}{HTML}{0058A3}
\newcolumntype{Y}{>{\raggedright\arraybackslash}X}
\newcommand{\MainChange}{+148}
\newcommand{\MainChangeLow}{+127}
\newcommand{\MainChangeHigh}{+171}
\newcommand{\MainChangeStd}{+149}
\newcommand{\MainRatio}{2.5}
\newcommand{\MainChangeAU}{+129}
\newcommand{\MainChangeIT}{+147}
\newcommand{\MainChangeSE}{+184}
\newcommand{\MainChangeRunIn}{+152}
\newcommand{\MainChangeFull}{+150}
\newcommand{\MainBootstrapLow}{+124}
\newcommand{\MainBootstrapHigh}{+173}
\newcommand{\RepeatBootstrapLow}{+15}
\newcommand{\RepeatBootstrapHigh}{+25}
\newcommand{\MainP}{$p<.001$}
\newcommand{\MainStdP}{$p<.001$}
\newcommand{\MainLeaveOutLow}{+141}
\newcommand{\MainLeaveOutHigh}{+160}

\newcommand{\OpHandoverMagnitude}{16}

\newcommand{\OpHandoverP}{$p<.001$}
\newcommand{\OpRepeat}{+20}
\newcommand{\OpRepeatMagnitude}{20}

\newcommand{\OpRepeatP}{$p<.001$}

\newcommand{\OpDisconnectMagnitude}{11}

\newcommand{\OpDisconnectP}{$p=.031$}

\newcommand{\OpFallbackMagnitude}{40}

\newcommand{\OpFallbackP}{$p=.004$}

\newcommand{\OpPlatformErrorMagnitude}{68}

\newcommand{\OpPlatformErrorP}{$p<.001$}

\newcommand{\OpDuration}{+67}
\newcommand{\OpDurationMagnitude}{67}

\newcommand{\OpMessagesMagnitude}{50}
\newcommand{\OpLatency}{+110}
\newcommand{\OpLatencyMagnitude}{110}
\newcommand{\OpLatencyTail}{+169}

\newcommand{\CostConversations}{12}
\newcommand{\CostResponses}{348}

\newcommand{\CostTurnVsClar}{+16}
\newcommand{\CostArm}{+82}
\newcommand{\CostArmLow}{+72}
\newcommand{\CostArmHigh}{+93}

\newcommand{\CostMatched}{+17}
\newcommand{\CostArmAdjusted}{+66}
\newcommand{\CostArmObserved}{+82}
\newcommand{\CostArmUnconstrained}{+187}
\newcommand{\CostShareAgent}{52}
\newcommand{\CostShareAgentJudges}{37}
\newcommand{\CostSharePostHandoverAgent}{26}
\newcommand{\CostSharePostHandoverFlow}{50}
\newcommand{\CostFlowJudgeShare}{73}
\newcommand{\CostFlowCalls}{7.8}
\newcommand{\CostAgentCalls}{3.7}
\newcommand{\CostPlannerWriteShare}{4}

\newcommand{\CostTurnsRatio}{2.9}
\newcommand{\CostFlowClarShare}{62}
\newcommand{\CostAgentTurnShare}{47}
\newcommand{\CostRoutingShare}{32}
\newcommand{\CostFlowInAgentShare}{21}
\newcommand{\CostClarIndex}{52}
\newcommand{\CostFlowEarlyWord}{eight}
\newcommand{\CostTurnSaving}{40}
\newcommand{\CostTurnSavingLow}{33}
\newcommand{\CostTurnSavingHigh}{46}
\newcommand{\CostArmRatio}{1.8}
\newcommand{\CostPrevArm}{+210}
\newcommand{\CostPrevJudgeShare}{70}
\newcommand{\CostPrevTurnReduction}{53}
\newcommand{\CostArmIndex}{182}

\title{From Deterministic Routing to Agentic Systems:\\
Operational Trade-offs in a Voicebot}

\author{Luca Bernecker \quad Oskar Rasmusson \quad Marcel Urrutia Nilsson \\
  \textbf{Mateusz Slominski \quad Peng Liu \quad Simon Hellbe} \\
  IKEA Retail (Ingka Group) \\
  Corresponding author: Peng Liu, \texttt{peng.liu4@ingka.ikea.com}}

\begin{document}
\maketitle

\begin{abstract}
Does an agentic design improve the operational performance of an LLM-based
customer-support voicebot, and at what cost? Field evidence is thin. We answer in
production, with a two-week A/B test at IKEA in Australia, Italy, and Sweden. It
compares a flow-based baseline, which follows predefined steps, with an agentic
rebuild in which a language model decides which tool to use at each step.
The agentic pipeline lifts the recorded containment rate, the share of calls that end without
a handover, error, early hang-up, or repeat contact within 30 minutes, by \MainChange\% overall (\MainP), with increases in every
market. The
trade-offs: repeat contact within 30 minutes is \OpRepeatMagnitude\% higher,
median interactions run \OpDurationMagnitude\% longer, and median backend response
time increases by \OpLatencyMagnitude\%. A separate cost analysis of the revised
combined-judge design finds an agentic turn about \CostTurnSaving\% cheaper than a
flow-based topic turn, but conversations contain more turns, so model cost per
conversation is about \CostArmRatio{} times as high. The agentic deployment is
thus associated with higher containment; whether it improves customer resolution
remains open. Results are relative changes only.
\end{abstract}

\section{Introduction}\label{sec:intro}
Customers who phone for help expect their problem to be solved quickly, and
every additional second of silence is noticeable. Voicebots have therefore long
been \emph{flow-based}: designers fix in advance which step may run next, and the
system follows that sequence of steps (the flow) once the caller's intent is
recognized. Our baseline is flow-based in this sense,
although several of its steps call language models. LLM agents work differently:
they choose tools, inspect the results, and revise their next action
\citep{yao2023react,schick2023toolformer}. They promise a single model that can
serve a broader range of requests, cope with incomplete information from the
caller, and be extended more easily. Agents add
latency and expense, introduce new failure modes, and, in benchmarks, behave
inconsistently when they must follow domain policies \citep{yao2025taubench}. The central question
is whether the promised gains appear in practice and what accompanies them. We
therefore ask: \emph{Does an agentic design improve the operational performance
of an LLM-based customer-support voicebot, and at what cost?} We measure
operational performance as the \emph{containment rate}, the share of calls that
the platform records as contained: calls that end without a handover to a human
advisor, a platform error, an early hang-up, silence from the caller, a repeat
contact within 30 minutes, or a closed contact center (Table~\ref{tab:metrics}).
We measure cost in two forms:
guardrail outcomes such as repeat contact and interaction length, and model cost. We do not measure whether callers' problems were solved, so greater
autonomy may improve operational performance without necessarily improving
customer outcomes.

Field evidence is scarce, so we answer in production. At IKEA we rebuilt the
steps of our flow-based voicebot as tools from which a language model chooses.
The model works inside a control layer that limits its tools, has a judge verify
each drafted reply, and hands the call to a human advisor when needed (a
\emph{handover}). We ran both versions in a live A/B test in
Australia, Italy, and Sweden, with the flow-based pipeline as the baseline. The
two pipelines differ in more than agency: prompts, validation, and language
models differ too. The comparison is therefore between two complete systems, not
between agency and its absence. We study the part of the system that decides what
to say, working from text transcripts, and leave out speech recognition and
speech synthesis. To protect company information, we report only percent
changes relative to the baseline.

On containment, the
agentic pipeline raises the rate by \MainChange\%, with an increase in every
market, but containment is
not quality \citep{walker1997paradise}: it records that a call ended in none of the
excluded ways, not that the caller's problem was solved. Callers also phone again within
30 minutes \OpRepeatMagnitude\% more often (repeat contact), the median interaction is
\OpDurationMagnitude\% longer, and median backend response time increases by
\OpLatencyMagnitude\%, while platform errors fall by \OpPlatformErrorMagnitude\%.
Cost, estimated separately for the revised combined-judge design, tells a
mixed story: an agentic turn costs about \CostTurnSaving\% less than a
flow-based topic turn, but agentic conversations contain more turns, so model
cost per conversation is about \CostArmRatio{} times as high. We therefore read the result as evidence that the agentic deployment
raised containment, but not yet that it solves more customers' problems.

\section{Related Work}\label{sec:related}
\paragraph{Dialogue systems and agents.}
Classical task-oriented systems split the problem into understanding the caller,
keeping track of the dialogue state, choosing the next action, and generating the
reply \citep{young2013pomdp}. PARADISE related user satisfaction to task success
and dialogue cost \citep{walker1997paradise}. The evaluated LLMs tracked what the
user wants less accurately than specialized models, but could complete dialogues
when given the correct information \citep{hudecek2023llms}. ReAct and Toolformer let
models act through tools \citep{yao2023react,schick2023toolformer}, and retrieval
ties answers to source documents \citep{lewis2020rag}. $\tau$-bench finds that
even state-of-the-art function-calling agents succeed on fewer than half of its
policy-constrained tasks, and that they are inconsistent across repeated
trials \citep{yao2025taubench}.

\paragraph{Control, latency, and cost.}
Rule-based guardrail layers \citep{rebedea2023nemo} and LLM judges
\citep{zheng2023judge} limit and check what a model says. Prompt caching reuses the computation for parts of a
prompt that recur \citep{gim2024promptcache}, and providers charge less for
cached input \citep{anthropic-caching}. Calling a cheaper model first and a
stronger one only when needed, and adapting prompts, also cut cost
\citep{chen2024frugalgpt}. Online experiments are the standard way to measure the
effect of a change, and they require checking that calls were assigned to the
arms as intended \citep{kohavi2020trustworthy,fabijan2019srm}. We study the operational and cost
trade-offs of an agentic design in a deployed comparison and a controlled cost
experiment.

\section{System Approach}\label{sec:system}
Both pipelines are dialogue services. Each request carries the transcript so far
and session information; the response is one text for the caller, a status (for
example, ongoing or handover), and optionally routing information. Speech
recognition (STT) and speech synthesis (TTS) are excluded.
Table~\ref{tab:terms} defines the contact-center and pipeline terms used in the
rest of the paper.

\begin{table*}[t]
\centering\small
\caption{Terms used in this paper. ``Agent'' and ``agentic'' always refer to the
automated system, never to customer-support staff, who are called human advisors.}
\label{tab:terms}
\begin{tabularx}{\textwidth}{>{\raggedright\arraybackslash}p{0.2\textwidth}Y}
\toprule
Term & Meaning \\
\midrule
Call, turn & A call is one phone call. A turn is one customer utterance together with the bot's single reply to it. \\
Runtime & The software around the planner that checks and runs its tool calls, enforces the limits on what it may do, and forwards handovers to queue classification. \\
Handover & The bot transfers the call to a human advisor. \\
Queue classification & A service shared by both pipelines. After a handover is decided, it works out which team's queue should receive the call and may ask the caller further questions. It is excluded from all cost figures. \\
Topic turn, clarification turn & On a topic turn, the platform has recognized a service topic and the bot answers from retrieved policy text. On a clarification turn, no topic is recognized and the bot asks a clarifying question without retrieval. \\
Judge & A model call that answers a yes/no question about a turn. \emph{Controller judges} decide what happens next (hand over, call complete). \emph{Validation judges} check the answer or its inputs (for example, whether the request is on topic, whether the context is relevant, whether the reply is toxic, and whether the evidence supports it, which guards against hallucination). \\
Planner, agentic pipeline & The planner is the language model of the agentic pipeline that chooses the next tool and drafts the reply. The agentic pipeline is the planner together with its tools, runtime, and validation judge. \\
\bottomrule
\end{tabularx}
\end{table*}

\subsection{Flow-Based Baseline}
The platform maps the caller's intent to a service topic, and the pipeline then
follows a predefined flow (Figure~\ref{fig:system}, top). On a topic turn, the
flow first retrieves policy text for the topic. It then makes several model calls
in parallel: one call writes the answer, and the others are judges. Three
controller judges decide whether to hand the call over, based on the conversation
or on the retrieved context, and whether the conversation is complete.
Validation judges check, for example, that the request is on topic and that the
retrieved context is relevant.
When the platform cannot identify a topic, the flow runs a clarification turn
instead, with the same judges and summary but no retrieval.
Language models therefore do the work inside several steps (writing the answer
and judging it), and the judges select among the possible next steps, but the
designers fixed the available steps and the transitions between them in advance;
no model chooses which tools to use. In our measurements, every model call of this
pipeline uses Gemini 3.1 Flash Lite.

\subsection{Agentic Pipeline}
\begin{figure*}[t]
\centering
\resizebox{\textwidth}{!}{%
\begin{tikzpicture}[
  >=Latex,font=\footnotesize,
  box/.style={draw,rounded corners=2pt,align=center,text width=26mm,minimum height=9mm,fill=white},
  gen/.style={box,minimum height=6mm,fill=cGen!70},
  ctl/.style={box,minimum height=6mm,fill=cCtl!70},
  val/.style={box,fill=cVal!80},
  sumn/.style={box,fill=cSum},
  plan/.style={box,fill=cPlan,text=white},
  every path/.style={->,thick}]
  \node[font=\small\bfseries,anchor=west] at (-1.3,4.2) {Flow-based: a fixed order of steps};
  \node[box] (f1) at (0,1.65) {Transcript and\\recognized intent};
  \node[box] (f2) at (3.4,1.65) {Retrieve policy text\\(topic turns only)};
  \node[gen] (f3) at (6.8,3.0) {Answer call};
  \node[ctl] (f4) at (6.8,2.1) {Controller judges};
  \node[val,minimum height=6mm] (f5) at (6.8,1.2) {Validation judges};
  \node[sumn,minimum height=6mm] (f7) at (6.8,0.3) {Summary call};
  \node[box] (f6) at (10.2,1.65) {Reply or\\handover};
  \draw (f1)--(f2); \draw (f2.east)--(f3.west); \draw (f2.east)--(f4.west); \draw (f2.east)--(f5.west); \draw (f2.east)--(f7.west);
  \draw (f3.east)--(f6.west); \draw (f4.east)--(f6.west); \draw (f5.east)--(f6.west); \draw (f7.east)--(f6.west);
  \node[font=\scriptsize,anchor=south] at (6.8,3.4) {run in parallel};
  \node[font=\small\bfseries,anchor=west] at (-1.3,-1.1) {Agentic: the planner chooses the steps};
  \node[box] (a1) at (0,-3.2) {Transcript and\\session context};
  \node[plan] (a2) at (3.4,-3.2) {Planner\\proposes tools};
  \node[box] (a3) at (6.8,-3.2) {Runtime checks\\and runs tools};
  \node[val] (a4) at (10.2,-3.2) {Judge gate:\\toxicity, evidence};
  \node[box] (a5) at (13.6,-3.2) {Reply or\\handover};
  \node[sumn] (a6) at (17.0,-3.2) {Summary call};
  \draw (a1)--(a2); \draw (a2)--(a3); \draw (a3)--(a4); \draw (a4)--(a5); \draw (a5)--(a6);
  \draw (a3.north) -- ++(0,5mm) -| node[pos=.25,above,font=\scriptsize]{tool results} (a2.north);
  \draw[dashed] (a4.south) -- ++(0,-5mm) -| node[pos=.25,below,font=\scriptsize]{repair feedback} (a2.south);
\end{tikzpicture}}
\caption{One customer turn in each pipeline, read from left to right; colors
match Figure~\ref{fig:cost}. Top: the flow-based pipeline runs a fixed order of
steps; on a topic turn it retrieves policy text and makes the answer, judge, and
summary calls in parallel. Bottom: the planner proposes a tool, the runtime runs it, and
the result returns to the planner (upper arrow) until the planner drafts a
reply; the judge gate can send the draft back for repair (dashed arrow). Arrows
show control flow, not time. In both pipelines, a handover passes the call to
queue classification (not shown).}
\label{fig:system}
\end{figure*}
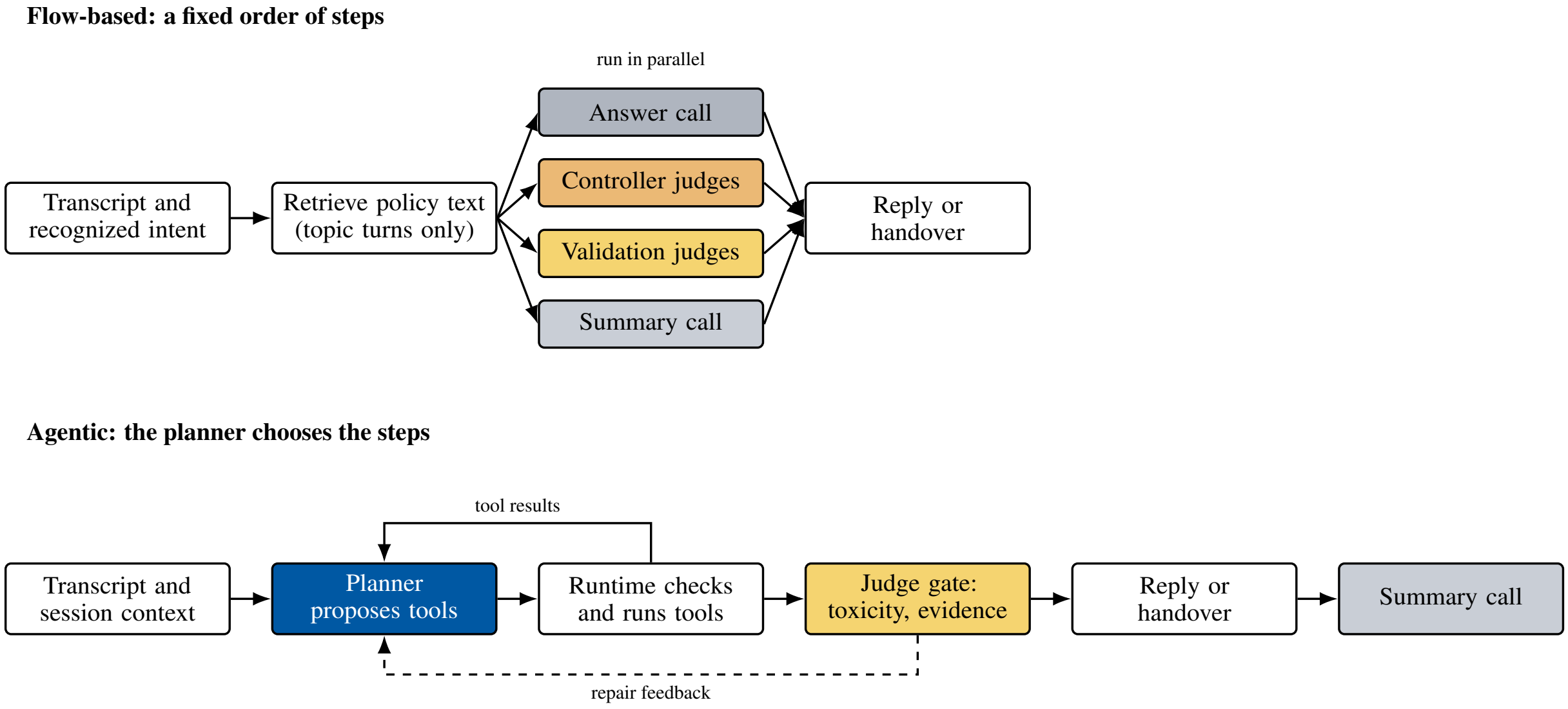

We rebuilt the baseline's flow steps as a set of tools, each with a fixed name,
fixed inputs, and fixed outputs that the runtime checks; the exact tool set is
not disclosed. Figure~\ref{fig:system} (bottom) follows one customer turn from left
to right. The transcript and session context go to the planner, which proposes the next tool call.
The runtime checks that the call is allowed, runs it, and returns the result to
the planner (upper arrow). The planner is \emph{bounded}: it may use only the tools that the runtime
allows, and it may repeat its loop of tool calls only a fixed number of times.
When it stops calling tools, it proposes the exact reply and a control outcome
(continue, complete, off-topic, or handover). The planner
itself therefore says whether the call should continue, finish, or be handed
over, and the agentic pipeline needs no separate controller judges. The draft
reply then passes a checkpoint, the \emph{judge gate}, where a validation judge
checks it for toxicity and for whether the retrieved evidence supports the reply,
which is a check against hallucination; both checks run in one model call. If the
judge rejects the draft, the feedback returns to the planner, which rewrites the reply (dashed arrow, ``repair''). Planner-generated replies reach the caller only after passing the judge gate; if
validation fails, a predefined recovery response or a handover is used instead.
On a handover, the call goes to queue classification. Because the start of every planner prompt is identical,
the model provider can cache it (Section~\ref{sec:setup}); we do not assume that
the conversation itself is cached.

The planner and the validation judge use only Claude Haiku 5.5, so planning and
checking rely on a single model; the per-turn summary call is the one exception
and uses Gemini 3.1 Flash Lite, the model of the whole flow-based pipeline. In the earlier
configuration, the two checks ran as separate Gemini 3.1 Flash Lite calls; the cost
analysis uses the current combined judge (Section~\ref{sec:setup}). A difference
in cost per turn therefore reflects the architecture and the choice of models
together, not the architecture alone.

\section{Experimental Setup}\label{sec:setup}
We compare the two pipelines in a live A/B test and measure their model cost
separately in a controlled replay.

\subsection{Design and Cohort}
We analyze 22 October to 4 November 2026 in Australia (AU), Italy (IT), and
Sweden (SE), split into an initial run-in week and an evaluation week (from 29 October).
Each call carries a flag from the platform's A/B test that says which
arm it belongs to. As a check on one day of traffic, only calls in the agentic
arm contained planner responses. We exclude calls that came before the first
call assigned to the agentic arm in their market (15 October in AU, 22 October
in IT and SE; about 2\% of candidates). Both arms are present on all 42
market-dates (each combination of market and day). We keep calls with errors,
calls that arrived while human support was closed, and calls that fell back to
the telephone menu.

Order status runs the same flow-based logic in both arms and is not part of the
change under test, so calls whose first recorded intent is order status are
excluded from the operational analysis in both arms.

\subsection{Data and Metrics}
The data are call-level records from the platform's source tables (arm, market,
day, outcome label, flags, duration, and number of customer messages) and the
voicebot's response logs (status and backend response time).

The primary outcome is the \emph{containment rate}. The platform assigns every
call exactly one outcome, and a call is contained only if it matches none of the
other outcomes. Containment is therefore a strict classification, not a measure
of resolution, and we have not validated its link to resolution. Table~\ref{tab:metrics} defines it and the
secondary outcomes. We call outcomes that could reveal harm hidden behind a
higher containment rate \emph{guardrails}; for them, a positive change means more
such calls. CSAT and model-inferred satisfaction are not used.

\begin{table*}[t]
\centering\small
\caption{Outcomes. Containment is the primary outcome; the others are secondary
outcomes or guardrails.}
\label{tab:metrics}
\begin{tabularx}{\textwidth}{>{\raggedright\arraybackslash}p{0.2\textwidth}Y}
\toprule
Outcome & Definition \\
\midrule
Containment rate & The share of calls with the platform outcome \emph{contained}. Each call has one outcome, and a call is contained only if it ends in none of the others: a handover (a platform error, the fallback intent, a request for a human advisor, or a transfer to a queue), an early disconnect, no customer input, a repeat contact within 30 minutes, or a closed contact center. Later repeat contacts do not count against it. \\
Repeat contact (30 min) & The platform records that the same caller contacted support again within 30 minutes, whatever the outcome of the first call. \\
IVR fallback & The platform flags the call as having fallen back to the telephone menu (IVR) at the routing step. \\
Early disconnect & The caller hangs up during the greeting or after the first reply. \\
Platform error, logged \texttt{ERROR} & A platform error is an error flag set by the telephony platform on the call. A logged \texttt{ERROR} is an error entry in the voicebot's own response log, which covers only part of the calls. \\
Interaction duration & The time between the first and last message of the call. \\
Customer messages & The number of non-empty customer messages in the call, excluding input time-outs. \\
Backend response time & The time, as logged, that the voicebot service takes to produce a reply. It excludes speech recognition and synthesis and is not the silence the caller hears. \\
\bottomrule
\end{tabularx}
\end{table*}

\subsection{Statistical Analysis}
\paragraph{Effect estimation and testing.}
The unit of analysis is the call. Every result is the percent change under
agentic assignment relative to the flow-based baseline (the ratio of the two
arms' rates minus one; +100\% is a doubling); no absolute rates, counts,
durations, or costs are reported. For each binary outcome, we estimate the risk
ratio with a 95\% interval on the log scale \citep{katz1978} and test the null
hypothesis that the ratio equals one with a two-sided Wald test on the log risk
ratio, which uses the same standard error. An unadjusted $p$-value below .05
therefore corresponds to an interval that excludes no change. Containment,
pooled over the markets in the evaluation week, is the single primary test and
is not adjusted. The three market-level containment tests and the six secondary
binary outcomes (handover, repeat contact, early disconnect, IVR fallback,
platform error, logged \texttt{ERROR}) each form a family, and we adjust their
$p$-values with the Holm--Bonferroni procedure \citep{holm1979}. The intervals
are not adjusted and remain nominal.

\paragraph{Robustness and assumptions.}
We standardize to common market weights, that is, give the markets the same
weights in both arms so that different market mixes cannot explain the change
(delta-method interval and Wald test). We resample whole dates with a paired
bootstrap that keeps both arms and all markets of a date together (10{,}000
replicates; \citealp{efron1979bootstrap}), to check that a few days do not drive
the result, and re-estimate the standardized effect leaving out one date at a
time. The run-in week and the full window are further consistency checks, not
additional tests. The tests assume independent calls; repeated callers could
violate this, so the $p$-values and intervals are nominal. The analysis is
exploratory: we chose the evaluation periods and the population
after the experiment had started, and a small $p$-value does not show that
agency caused the difference. With this many calls, even small differences give
small $p$-values, so we emphasize effect sizes and intervals.

\paragraph{Descriptive outcomes, cost uncertainty, and software.}
Interaction duration, customer messages, and logged backend response time are
summarized by medians (and one 95th percentile) and compared as relative
differences, without intervals or tests; because these are not means, a $t$-test
would answer a different question. Cost comparisons are not hypothesis tests:
their 95\% intervals are percentile intervals from resampling the synthetic
conversations with replacement (4{,}000 resamples), with the field turn mix held
fixed. All statistics are scripted in Python (NumPy, pandas) and tested against
the saved aggregates.

\subsection{Cost Measurement}
The production logs do not record token usage, so we replayed
\CostConversations{} scripted English (Australia) FAQ conversations through both
pipelines in a development environment (read-only retrieval, no customer data or
actions) and recorded provider-reported usage for every model call
(\CostResponses{} responses), with the same customer statements in both
pipelines. Tokens are priced at public EU list prices
\citep{google-model-pricing,google-partner-pricing,anthropic-pricing}. Both
pipelines get the same caching assumption: the reusable instruction prefix of a
call is priced at 95\% cache reads and 5\% writes, the deployment team's
estimate, wherever the provider's minimum cacheable length is met (4,096 tokens
for Gemini, 512 for Claude Haiku 5.5;
\citealp{google-context-cache,anthropic-caching}).

We estimate the mean cost of a conversation by multiplying each turn type's
measured unit cost by its mean count per logged field conversation and summing
over types. The counts come from a sample of 50 field conversations per arm (100
in total), restricted to those with logged model responses (96\% of the
flow-based and 84\% of the agentic sample), and include turns that the platform
sends after a handover. Queue classification, which both pipelines share, is excluded. The
main costs use the current agentic design (Section~\ref{sec:system}), with one
judge call for toxicity and evidence support; we also price the earlier
configuration with two Gemini judges (the closest available record of the trial
configuration, not a verified deployment record) in a run on the same day.
Sensitivity analyses use the caching that the providers reported, flow-based
transcripts lengthened to the average field transcript length, and a
counterfactual that applies Gemini cache pricing to every prefix regardless of
the minimum length.

\section{Results}\label{sec:results}
\subsection{Operational Results}
Values are evaluation-week percent changes under
agentic assignment relative to the flow-based baseline (Table~\ref{tab:main}).

\paragraph{Containment.}
The containment rate is \MainChange\% higher (95\% interval
\MainChangeLow\% to \MainChangeHigh\%, \MainP), about \MainRatio{} times the
baseline rate. The increase holds in every market (\MainChangeAU\% AU,
\MainChangeIT\% IT, \MainChangeSE\% SE) and after market standardization
(\MainChangeStd\%, \MainStdP). Resampling whole days (the paired bootstrap) gives
\MainBootstrapLow\% to \MainBootstrapHigh\%, and dropping any single day gives
\MainLeaveOutLow\% to \MainLeaveOutHigh\%. The effect is similar in the run-in
week (\MainChangeRunIn\%) and over the full window (\MainChangeFull\%).

\begin{table}[t]
\centering\small
\caption{Evaluation-week change under agentic assignment relative to the flow-based baseline, with nominal 95\% intervals on the rate ratio. +100\% means twice the baseline rate and $-$50\% half of it. $p$: two-sided Wald test that the rate ratio equals one; pooled containment is the primary test (unadjusted), market-standardized containment is a sensitivity analysis (unadjusted), and market-level containment and the guardrail block are Holm-adjusted within their families of three and six tests. A call can fall under several flags, a logged ERROR can be observed only where response logs exist, and the last block compares medians and one 95th percentile, for which no intervals or tests are computed.}
\label{tab:main}
\begin{tabularx}{\linewidth}{Xrr}
\toprule
Outcome & Change [95\% interval] & $p$ \\
\midrule
\multicolumn{3}{l}{\emph{Containment rate}} \\
\quad All (pooled) & +148\% [+127\%, +171\%] & $<$.001 \\
\quad AU & +129\% [+92\%, +172\%] & $<$.001 \\
\quad IT & +147\% [+119\%, +178\%] & $<$.001 \\
\quad SE & +184\% [+131\%, +248\%] & $<$.001 \\
\quad Market-standardized & +149\% [+128\%, +172\%] & $<$.001 \\
\multicolumn{3}{l}{\emph{Guardrails and secondary outcomes}} \\
\quad Handover & $-$16\% [$-$17\%, $-$15\%] & $<$.001 \\
\quad 30-min repeat contact & +20\% [+14\%, +26\%] & $<$.001 \\
\quad Early disconnect & +11\% [+0.9\%, +21\%] & .031 \\
\quad IVR fallback & +40\% [+13\%, +73\%] & .004 \\
\quad Platform error & $-$68\% [$-$75\%, $-$58\%] & $<$.001 \\
\quad Logged ERROR & $-$68\% [$-$73\%, $-$64\%] & $<$.001 \\
\multicolumn{3}{l}{\emph{Call length and delay (no intervals)}} \\
\quad Median time with the bot & +67\% & -- \\
\quad Median customer messages & +50\% & -- \\
\quad Median backend response & +110\% & -- \\
\quad 95th-percentile backend response & +169\% & -- \\
\bottomrule
\end{tabularx}
\end{table}

\paragraph{Guardrails, call length, and delay.}
In the guardrail block of Table~\ref{tab:main}, a positive change means more such
calls than under the baseline, and the $p$-values are Holm-adjusted across the six
outcomes. Handover is \OpHandoverMagnitude\% lower (\OpHandoverP), but recorded
30-minute repeat contact is \OpRepeatMagnitude\% higher (\OpRepeatP;
\RepeatBootstrapLow\% to \RepeatBootstrapHigh\% in the bootstrap), and
IVR-fallback classifications rise by \OpFallbackMagnitude\% (\OpFallbackP).
Early disconnect is \OpDisconnectMagnitude\% higher (\OpDisconnectP). Platform errors and logged \texttt{ERROR} are each about
\OpPlatformErrorMagnitude\% lower (both \OpPlatformErrorP), although logging covers only part of the
calls. The median bot interaction is \OpDurationMagnitude\% longer, median
customer messages increase by \OpMessagesMagnitude\%, and median logged backend
response time increases by \OpLatencyMagnitude\% (95th percentile,
\OpLatencyTail\%); this is the time the backend takes to produce a reply, not the
silence a caller hears, which also includes speech recognition and synthesis.

IVR fallback is not a like-for-like guardrail: every flow-based fallback was also
a platform-error handover, whereas most agentic fallbacks occurred in calls in
which the caller never spoke, and fallbacks after a handover were about 60\%
rarer. The rise points the same way in both study weeks and in every market; we
did not investigate its cause.

\begin{figure*}[t]
\centering
\includegraphics[width=\textwidth]{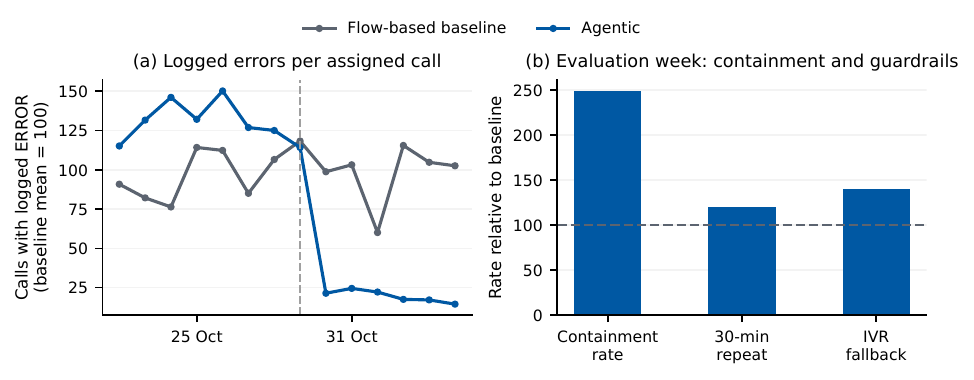}
\caption{Guardrails over time and in the evaluation week. (a)~Daily share of
assigned calls with a logged ERROR, indexed to the flow-based mean over the
window (= 100); the dashed vertical line starts the evaluation week. (b)~Rates
under agentic assignment as a multiple of the flow-based rate (dashed line =
100): 200 would mean twice the baseline rate. A call can fall under more than
one outcome, so the bars should not be summed.}
\label{fig:guardrails}
\end{figure*}

In Figure~\ref{fig:guardrails}(a), agentic calls logged more errors than the
baseline at first and far fewer from 30 October on; we cannot attribute this
drop to a specific fix.

\subsection{Model Cost}
\begin{figure*}[t]
\centering
\includegraphics[width=\textwidth]{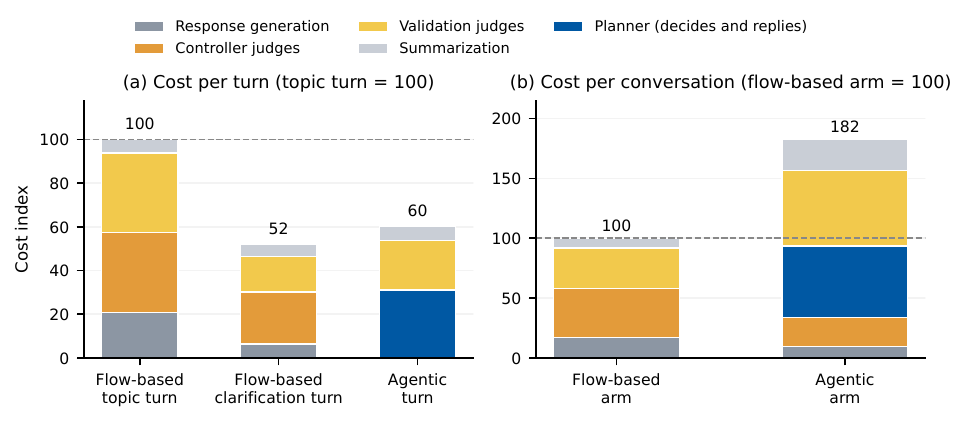}
\caption{Model cost of the two designs, indexed to the flow-based pipeline
(= 100; dashed line), with the same 95/5 caching assumption where the provider
minimum allows. Colors split each bar into answer generation, controller judges,
validation judges, summary, and the planner. The two panels use different
baselines. (a)~Mean cost of one customer turn of each type in
\CostConversations{} matched synthetic conversations; a flow-based topic turn =
100. (b)~Mean cost per conversation: per-turn costs from (a) weighted by the
turn mix of the logged conversations in a sample of 50 per arm
(Table~\ref{tab:turn-mix});
flow-based arm = 100. Queue classification, retrieval,
speech, and infrastructure are excluded.}
\label{fig:cost}
\end{figure*}

\paragraph{Cost per turn (Figure~\ref{fig:cost}a).}
A flow-based clarification turn costs about \CostClarIndex{} (topic turn = 100)
because it retrieves nothing, and an agentic turn, which includes all planner
calls, the validation judge, and the summary, costs about
\CostTurnSaving\% less than a topic turn (95\% interval from resampling the
synthetic conversations: \CostTurnSavingLow\% to \CostTurnSavingHigh\% less) but
\CostTurnVsClar\% relative to a clarification turn. The flow-based
pipeline makes about \CostFlowCalls{} model calls per topic turn, with
\CostFlowJudgeShare\% of its cost in judges; an agentic turn makes about
\CostAgentCalls{} calls, with \CostShareAgent\% of its cost in the planner and
\CostShareAgentJudges\% in the validation judge.

\paragraph{Cost per conversation (Figure~\ref{fig:cost}b, Table~\ref{tab:turn-mix}).}
Weighting the per-turn costs by the field turn mix (Table~\ref{tab:turn-mix}):
in the flow-based pipeline, turns in which only the queue classifier runs make no
dialogue-model call and are not counted, so its conversations consist of
clarification (\CostFlowClarShare\%) and topic turns.
Agentic-arm conversations contain \CostTurnsRatio{} times as many model turns.
Agentic turns make up \CostAgentTurnShare\%, and turns still answered by the
flow-based pipeline make up \CostFlowInAgentShare\%; these include turns that the
platform sends after a handover, which the flow-based pipeline answers in both
arms and which make up about \CostSharePostHandoverFlow\% of the flow-based arm's
model cost and \CostSharePostHandoverAgent\% of the agentic arm's. Routing turns
(\CostRoutingShare\%) occur while queue classification asks the caller which
team they need; the agentic pipeline then calls only the summary model.

Summed over turn types, the agentic arm's bar in panel~(b) reaches about \CostArmIndex{} when
the flow-based arm is 100, that is, \CostArm\% relative to the flow-based arm
(\CostArmLow\% to \CostArmHigh\%), or about \CostArmRatio{} times as
much. The
difference comes from conversations containing more turns, not from a more
expensive turn. The synthetic
scripts show the same pattern: the flow-based pipeline ended \CostFlowEarlyWord{} of the twelve
conversations before the script was finished, by declaring them off-topic or
handing them over, whereas the agentic pipeline returned a completed status in all twelve; the
per-conversation difference in these matched scripts is \CostMatched\%. Only the Claude Haiku 5.5 calls, the
planner and the validation judge, receive the caching discount: no Gemini
instruction prefix reaches even half of Gemini's caching minimum. The planner
wrote only \CostPlannerWriteShare\% of its reusable prefix to the cache and read
the rest. The conclusion holds
with the caching that the providers reported (\CostArmObserved\%), with
lengthened flow-based transcripts (\CostArmAdjusted\%), and with the Gemini
discount on every prefix (\CostArmUnconstrained\%, which makes the agentic arm
look even more expensive).

\paragraph{Judge redesign.}
In the earlier two-judge configuration, the agentic arm's cost per conversation
was \CostPrevArm\% relative to the flow-based arm, and the two Gemini judges took \CostPrevJudgeShare\% of an agentic turn. The combined Claude Haiku 5.5 judge
lowers the measured cost of an agentic turn by about \CostPrevTurnReduction\% and
the conversation-level difference to \CostArm\%. The two runs also differ in
judge prompts and in an added planner instruction, so the saving cannot be
attributed to merging the checks alone.

\begin{table}[t]
\centering\small
\caption{Turn mix behind Figure~\ref{fig:cost}b. Calls: model calls per turn in the synthetic conversations. Flow arm and Agentic arm: share of each arm's model turns, from the logged conversations in a sample of 50 per arm (rounded). Agentic-arm calls also contain turns answered by the flow-based pipeline; they appear in the flow-based rows. The last row compares the number of model turns per conversation (flow-based arm = 100).}
\label{tab:turn-mix}
\begin{tabularx}{\linewidth}{>{\raggedright\arraybackslash}Xrrr}
\toprule
Turn type & Calls & Flow arm & Agentic arm \\
\midrule
Flow-based topic turn & 7.8 & 37\% & 7\% \\
Flow-based clarification turn & 7.0 & 62\% & 14\% \\
Agentic turn & 3.7 & -- & 47\% \\
Routing turn (summary only) & 1 & -- & 32\% \\
\midrule
Model turns per conversation, index & & 100 & 286 \\
\bottomrule
\end{tabularx}
\end{table}

\section{Discussion}\label{sec:discussion}
Our results show higher recorded containment under the agentic deployment
without establishing better customer outcomes. Because the two systems differ in
more than agency, we cannot attribute the difference to autonomy alone. The
gain comes with more repeat contact, more fallback calls, and longer
interactions. Containment is an operational classification: it records that the
call ended in none of the excluded ways, so the gain may or may not reflect
resolution. It already excludes callers who contact support again within 30
minutes, but not those who return later, and the higher repeat-contact rate
warns that some calls may not have been solved. The additional work before each
reply (evidence inspection, judge verification, repair) is consistent with the
slower backend response, which matters on the phone
\citep{stivers2009universals}, but we cannot say which step causes the delay.

For cost, the agentic pipeline is not expensive per turn; it is expensive because
its conversations contain more turns. Its model cost per conversation is about
\CostArmRatio{} times that of the flow-based pipeline. This estimated increase
accompanies the revised design, and it should be weighed against the human
handling that containment may avoid, which we did not cost. The judge redesign
(Section~\ref{sec:results}) shows that this cost is not fixed.

\section{Conclusion}\label{sec:conclusion}
We asked whether an agentic design improves the operational performance of an
LLM-based customer-support voicebot, and at what cost. In our A/B test, the
agentic deployment was associated with higher recorded containment in every
market, and platform errors decreased by
\OpPlatformErrorMagnitude\%. The cost is a set of trade-offs: more repeat contact
(\OpRepeat\%), longer median interactions (\OpDuration\%), a slower median
backend response (\OpLatency\%), and, for the revised design, an estimated
\CostArmRatio{} times the model cost per conversation because conversations
contain more turns. Because the two systems differ in more than agency, these
findings support an operational benefit of the deployed agentic system, not an
effect of agency itself. The key open question is whether contained calls were
solved, or whether longer conversations led some callers to give up: a caller
who hangs up after several turns and does not call back within 30 minutes still
counts as contained, and the rise in repeat contact suggests this happens. The
findings
therefore support considering the agentic design where containment is an
operational priority, while evaluating resolution, repeat contact, latency, and
total service cost, including human handling and complete logging of model
usage, before broader adoption.

\section{Future Work}\label{sec:future}
The most important follow-up is to test whether contained conversations are
truly contained, that is, whether the caller's problem was solved rather than
abandoned. This could combine blind review of sampled contained calls, short
post-call surveys, and recontact tracking beyond 30 minutes and across
channels. Three further directions address open questions.

First, model usage should be logged in production so that cost can be measured
on field traffic. Second, speech recognition and synthesis should be evaluated,
including whether they behave identically in both arms.

Third, cost can be lowered further. The validation judge could receive only the
draft reply and the evidence it relies on instead of the whole conversation, or
the evidence check could run only when the reply states policy facts, in the
spirit of cascades that call an expensive step only when needed
\citep{chen2024frugalgpt}. Because the judge is the main safeguard against hallucination, each change must
be tested for missed unsafe or unsupported replies. Outside the planner, the turn
after a handover still runs the flow-based pipeline's full set of answer and
judge calls in both arms, a substantial share of model cost
(Section~\ref{sec:results}); skipping those calls where no answer is needed
would make both pipelines cheaper.

\section*{Limitations}
\textbf{Design.} The comparison covers two complete systems that differ in
model, prompts, validation, and routing, and we analyzed it after the fact. It
does not isolate the effect of agency itself. We could not
verify how calls were assigned to the arms, whether the test was ever paused, or
which version ran on each study day; AU started a week before IT and SE, and bug
fixes continued during the window (the logged-error drop around 29--30 October
is not attributed).

\textbf{Models.} The arms use different models: Gemini 3.1 Flash Lite in the
flow-based pipeline and Claude Haiku 5.5 for the agentic planner and judge.
These differ in capability, latency, and pricing, so the observed differences
may partly reflect the model rather than the agentic design. A fair comparison
would be like-for-like.

\textbf{Population.} The exclusion of order-status calls was chosen after the
experiment started and relies on recorded intents, which may differ between
pipelines.

\textbf{Statistics.} Calls may not come from different people, so the $p$-values and intervals are
only nominal; the Holm adjustment covers only the families defined in
Section~\ref{sec:setup}, we compute no tests for medians or costs, and the
bootstrap can resample only seven evaluation days.

\textbf{Measurement.} The containment rate and the 30-minute repeat flag come from
the platform's own classification, which we have not checked against what
customers experienced; the classification ignores repeat contacts after 30
minutes. The logs are incomplete, and we have no measure of the
delay callers hear, no customer satisfaction scores (CSAT), and no direct
response-quality measurements---such as blind human ratings of factual accuracy,
policy grounding, helpfulness, or spoken naturalness---on production transcripts.
We did not check that STT and TTS behaved identically in both arms.

\textbf{Reporting.} Percent changes depend on baselines we do not report and
cannot be converted into absolute gains.

\textbf{Cost.} Unit costs come from \CostConversations{} synthetic English
FAQ conversations run in a development environment with the current code,
combined with the field turn mix of the logged sample conversations, so the
intervals exclude uncertainty from that sample. Costs are not measured on
production traffic, in other languages, or with the exact trial versions (the
current combined judge replaces the earlier two-judge configuration, whose
deployment we could not verify). The logs do not show why the platform sends
turns after a handover or whether the caller hears the reply. Queue classification, human handling, retrieval,
speech, and infrastructure are excluded, and list prices are not invoices.

\textbf{Generality.} Two weeks,
three markets, and shared human-staffed queues limit extrapolation.

\section*{Ethics Statement}
Only aggregate outcomes and numeric metadata were used; no customer text or
identifiers are exported. The synthetic conversations used invented statements and
read-only development retrieval. No absolute company figures are published. Publication
approval is pending.

\section*{Competing Interests}
All authors are affiliated with IKEA Retail (Ingka Group). The study evaluates voicebot systems
that the company operates and that some of the authors helped develop, and it
uses the company's production traffic. Because baseline rates are withheld for
confidentiality, readers cannot verify absolute effect sizes; we therefore report
guardrail outcomes and costs alongside the primary outcome.

\section*{Author Contributions (CRediT)}
\textbf{Luca Bernecker:} Conceptualization; Software; Methodology; Formal analysis; Visualization;
Writing -- original draft. \textbf{Oskar Rasmusson:} Conceptualization; Methodology; Writing --
review \& editing. \textbf{Marcel Urrutia Nilsson:} Writing -- review \& editing.
\textbf{Mateusz Slominski:} Supervision; Writing -- original draft.
\textbf{Peng Liu:} Project administration;
Writing -- review \& editing.
\textbf{Simon Hellbe:} Writing -- review \& editing.

\section*{Acknowledgments}
We thank Thomas Ghilain-M{\aa}rtensson, Product Owner, for his excellent
project leadership. By setting clear priorities and keeping the work focused on
the aspects that matter most to customers and to the business, he provided the
direction that made this study possible.
We also thank the entire team for testing, data analysis, and backend
development of the infrastructure behind the voicebot.

\bibliography{references}

\end{document}